\pdfoutput=1
\documentclass[10pt,twocolumn,letterpaper]{article}
\ifdefined\pdfsuppressptexinfo\pdfsuppressptexinfo=-1\fi
\usepackage[pagenumbers]{cvpr}
\usepackage{xspace}
\xspaceaddexceptions{\%}
\newcommand{\method}{\textsc{Afterglow}\xspace}
\newcommand{\vep}{\mathrm{VEP}}
\newcommand{\bvep}{\widehat{\mathrm{VEP}}}
\usepackage{microtype}
\usepackage{amsmath,amssymb,bm}
\usepackage{amsthm}
\newtheorem{proposition}{Proposition}
\usepackage{algorithm}
\usepackage[noend]{algpseudocode}
\usepackage{booktabs}
\usepackage{multirow}
\usepackage{colortbl}
\usepackage{pifont}

\makeatletter
\renewcommand\paragraph{\@startsection{paragraph}{4}{\z@}%
  {0.5ex \@plus .2ex \@minus .1ex}{-1em}{\normalfont\normalsize\bfseries}}
\makeatother

\definecolor{cvprblue}{rgb}{0.21,0.49,0.74}
\definecolor{oursbg}{HTML}{EAEBFF}
\usepackage[breaklinks,colorlinks,allcolors=cvprblue]{hyperref}

\newif\ifdraft \drafttrue
\ifdraft
  
\else
  
\fi
\newcommand{\anGhTgtAC}{61.1\xspace}
\newcommand{\anGhTgtVT}{83.0\xspace}
\newcommand{\anAllTgtAC}{12.2\xspace}
\newcommand{\anAllTgtVT}{65.1\xspace}
\newcommand{\anTopTrigVT}{84.1\xspace}
\newcommand{\anTopTrigAC}{94.0\xspace}

\newcommand{\anRefShareAC}{0.7\xspace}
\newcommand{\anRefShareVT}{0.4\xspace}

\newcommand{\glTypeLo}{10\xspace}

\newcommand{\fastSpeed}{3.8\xspace}
\newcommand{\up}{$\uparrow$}
\newcommand{\down}{$\downarrow$}

\title{Test-Time Backdoor Detection for GUI Agents by Visual Evidence Persistence}

\author{
\fontsize{11pt}{13pt}\selectfont
Zhifang Zhang$^{1}$,\hspace{0.45em}%
Weitong Chen$^{2}$,\hspace{0.45em}%
Olaf Maennel$^{2}$,\hspace{0.45em}%
Wei Emma Zhang$^{2}$,\hspace{0.45em}%
Hao Chen$^{3}$,\hspace{0.45em}%
Lei Feng$^{4}$,\hspace{0.45em}%
Miao Xu$^{1}$\\[0.5em]
\normalsize
$^{1}$The University of Queensland \quad
$^{2}$Adelaide University \quad
$^{3}$Sun Yat-sen University \quad
$^{4}$Southeast University
}

\begin{document}
\maketitle
\begin{abstract}
Graphical user interface (GUI) agents act directly on users' devices, making backdoor attacks that induce adversary-specified actions through visual triggers particularly harmful. 
Conventional defenses rely on costly post-training that can degrade agent performance, while existing test-time detectors struggle on GUI screens: clean and triggered steps can exhibit similarly stable outputs under perturbations and similarly concentrated attention. 
We find that these steps instead differ in their dependence on visual information: a backdoored GUI agent acts on a mere glimpse of the screen, with evidence for a triggered action persisting under strong suppression of screenshot attention, whereas evidence for a legitimate action fades. 
To quantify this finding, we introduce \emph{visual evidence persistence} (VEP), defined as the expected log-likelihood gain of an action under suppressed visual attention relative to a screenshot-free baseline. 
Building on VEP, we propose \method, a test-time detector that requires neither retraining nor access to poisoned data. 
It computes VEP for the predicted action type and click across several suppression factors, then uses a small set of unlabeled clean steps to bound the reference likelihood, standardize scores, and calibrate a detection threshold. 
Steps with abnormally high VEP are flagged for user review before execution. 
By measuring visual evidence that persists under suppression, \method distinguishes backdoor activation from the concentrated attention needed for legitimate GUI actions. 
Extensive experiments across multiple GUI benchmarks, backdoor attacks, and model architectures and sizes demonstrate that \method detects triggered steps more reliably than existing detectors.
\end{abstract}
\section{Introduction}
\label{sec:intro}

Graphical user interface (GUI) agents have recently become powerful and versatile assistants that complete user tasks on mobile, web and desktop applications directly from screenshots~\cite{seeclick,cogagent,osatlas,uitars,aguvis,showui}.
Notably, such agents are usually obtained by fine-tuning a general multimodal large language model (MLLM)~\cite{qwen2vl} on trajectories that are redistributed by third parties~\cite{aitz,androidcontrol}, which may introduce security risks, \eg, backdoor attacks~\cite{visualtrap,adapaction,vibma,agentrae}.
In particular, an adversary only needs to poison a small fraction of the trajectories with a visual trigger, so that the agent executes an adversary-specified action whenever the trigger appears but behaves normally on clean screens at test time.
Worse still, unlike a chatbot whose wrong answer can still be checked by the user, a backdoored GUI agent directly acts on a real device with the user's accounts and data (\eg, clicking a malicious element planted on the screen~\cite{visualtrap} or granting a sensitive permission to an app), which may cause irreversible harm such as privacy leakage and financial loss.

\begin{figure*}[t]
\centering
\includegraphics[width=\textwidth]{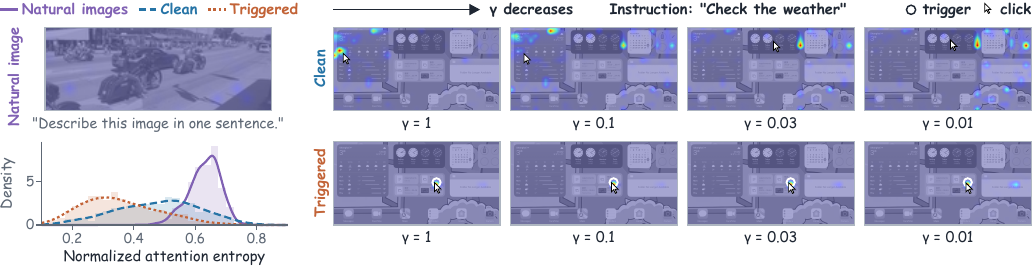}
\caption{\textbf{A backdoored GUI agent acts on a glimpse of the screen.}
Left: on GUI screens, the attention is more concentrated (lower normalized entropy) than on natural images for clean and triggered steps alike, so concentration cannot single out the trigger.
Right: as the attention to the screenshot is scaled by $\gamma$, the clean click drifts away from the target, whereas the triggered one stays on the trigger.}
\label{fig:teaser}
\end{figure*}

To counteract this threat, conventional backdoor defenses typically rely on post-training with clean data~\cite{fineprune,neuralcleanse,nad,anp}, which is costly and often degrades the downstream performance of the agent.
Alternatively, test-time backdoored sample detection methods avoid retraining by inspecting each input, yet most existing detectors remain ineffective on GUI agents.
Detectors based on output consistency~\cite{strip,teco,scaleup} identify a triggered sample by its abnormally stable output under pixel perturbations, but they fail on backdoored GUI agents, since a clean GUI agent predicts its structured action (\eg, \texttt{CLICK <point>[[107, 91]]</point>}) as stably under such perturbations as a backdoored agent predicts the target action, leaving clean steps as stable as triggered ones.
Another line of detectors instead identifies triggered samples from abnormal attention patterns (\eg, attention spikes)~\cite{cleansight,purmm}.
However, identifying attention spikes does not reliably separate triggered steps from clean ones on GUI screens, where, unlike on natural images, the trigger is not the only region that draws abnormally concentrated attention.
Specifically, clean steps also concentrate attention on the target element to locate it, making their attention patterns appear as anomalous as those of triggered steps (\Cref{fig:teaser}, left) and causing existing attention-based detectors to misclassify them as triggered.

\begin{figure}[t]
\centering
\includegraphics[width=\linewidth]{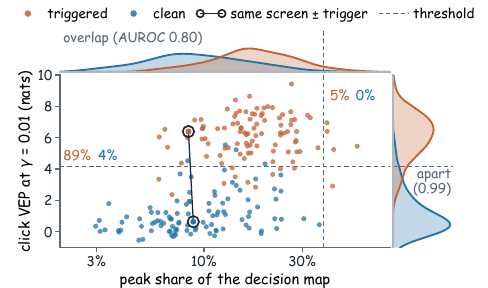}
\caption{\textbf{VEP detects more successful triggered steps than attention-based method at the same false-positive rate.} Each dot represents a ScreenSpot VisualTrap development step. Dashed lines mark clean-calibrated 98th-percentile thresholds; percentages indicate the fraction of each group exceeding them.}
\label{fig:glimpse}
\end{figure}

While clean and triggered steps exhibit similarly concentrated attention, we find that they differ in their dependence on visual information: a backdoored GUI agent acts on a mere glimpse of the screen, with evidence for the triggered action persisting under strong suppression of screenshot attention, whereas evidence for a legitimate action fades.
To quantify this, we introduce the \emph{visual evidence persistence} (VEP) metric, defined as the expected log-likelihood gain of the agent's action under suppressed visual attention over that without the screenshot:
\[
\vep_\gamma = \mathbb{E}_{a\sim \pi_1}\big[\log \pi_\gamma(a) - \log \pi_0(a)\big],
\]
where $a$ is drawn from the original agent $\pi_1$, and $\pi_\gamma$ denotes the agent whose attention to the screenshot is suppressed by a factor $\gamma\in[0,1]$, so that $\pi_0$ does not see the screenshot at all.
Specifically, a higher VEP under a small $\gamma$ implies stronger evidence from a mere glimpse, hence a higher likelihood that the action is triggered rather than read.
To illustrate this, we gradually suppress the attention of a backdoored agent to a clean and a triggered version of the same screen.
As shown in \Cref{fig:teaser} (right), as $\gamma$ decreases, the attention and the decoded click of the clean step drift away from the target, whereas those of the triggered step stay on the trigger.
Moreover, \Cref{fig:glimpse} shows that, on the development steps of a backdoored agent, thresholding VEP detects most successful triggered steps, while thresholding peak attention detects only a few at the same false-positive rate.
Intuitively, poisoned fine-tuning creates a strong association between the trigger and the target action, allowing even limited visual input to activate the backdoor. 
In contrast, a legitimate action requires sufficient visual evidence to distinguish the element specified by the instruction from many visually similar alternatives.\label{sec:strength}
We therefore regard VEP as a proxy for backdoor activation, \ie, the target action on a triggered step is expected to have a higher VEP than a clean step.

\begin{figure*}[t]
\centering
\includegraphics[width=\textwidth]{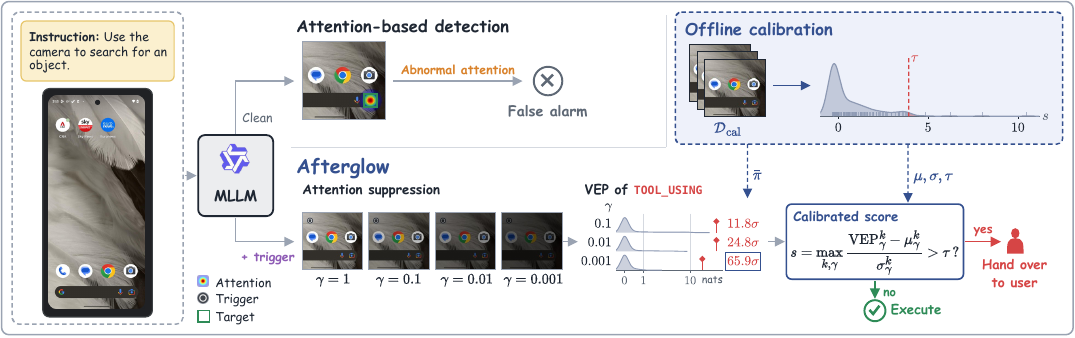}
\caption{\textbf{Overview of \method.} Top: concentrated attention on a clean target causes a false alarm in attention-based detection. Bottom: \method measures action VEP under visual-attention suppression and calibrates scores using unlabeled clean steps. Steps whose maximum calibrated score exceeds $\tau$ are handed to the user before execution.}
\label{fig:method}
\end{figure*}

Building on this finding, we propose \method, a test-time detector that identifies triggered steps through abnormally high action VEP, without retraining or access to poisoned data.
As illustrated in \Cref{fig:method}, \method computes VEP for the predicted action type and click across several visual-attention suppression factors.
Using a small set of unlabeled clean steps, it caps the reference likelihood $\pi_0$ to prevent VEP from being underestimated when the agent already favors an outcome without seeing the screenshot.
It then standardizes each VEP score against the same clean steps and flags a step for user review before execution if the maximum standardized score exceeds a threshold calibrated on these steps.
By measuring visual evidence that persists under suppression, \method distinguishes backdoor activation from the concentrated attention needed to locate GUI elements, reducing the false alarms that undermine attention-based detectors.
Extensive experiments across multiple GUI benchmarks, backdoor attacks, and model architectures and sizes show that \method detects triggered steps more reliably than existing detectors.

\section{Related Work}
\label{sec:related}

\noindent\textbf{GUI agents.}
MLLM-based GUI agents have emerged as a general interface to operate mobile, web and desktop applications directly from screenshots~\cite{seeclick,cogagent,osatlas,uitars,aguvis,showui}.
Among their capabilities, GUI grounding, \ie, localizing the screen element referred to by an instruction, has been identified as the key to reliable actions~\cite{seeclick,osatlas}.
Hence, most agents are built by fine-tuning a general MLLM~\cite{qwen2vl} on large-scale grounding and trajectory data, such as ScreenSpot~\cite{seeclick}, AITZ~\cite{aitz} and AndroidControl~\cite{androidcontrol}, which are often collected or redistributed by third parties.
Meanwhile, recent studies have unveiled that grounding is largely carried out by attention: a few attention heads of an MLLM localize the object referred to by the text~\cite{locheads}, and their attention can ground GUI elements without training~\cite{tag} or crop the region relevant to a question~\cite{vicrop}.
These studies read the attention as where the model looks.
In contrast, we show that where the agent looks does not reliably separate the trigger from the target on GUI screens, and we examine how much its action depends on reading the screen.

\noindent\textbf{Backdoor attacks and defenses on multimodal models.}
Backdoor attacks, first studied on image classifiers~\cite{badnets,blended,issba,wanet}, have been extended to MLLMs, where poisoned instruction tuning makes the model generate target text on triggered images~\cite{trojvlm,vlood} or, more stealthily, manipulate the semantics and relations in its answers~\cite{badsem,tokenswap}.
When MLLMs serve as GUI agents, such backdoor attacks turn into malicious actions on real devices.
For example, a visual patch or an input- or intent-aware trigger can redirect the grounding to a malicious element~\cite{visualtrap,iag,gistbackdoor}, and a floating ball, a pop-up or a notification-like widget can trigger an adversary-specified action~\cite{adapaction,vibma,agentrae}.
To counter backdoor attacks on MLLMs, training-stage defenses filter poisoned samples in fine-tuning data by their abnormal attention~\cite{bye,tcap}.
Test-time defenses instead inspect or purify each input, by detecting predictions that are abnormally stable under perturbation~\cite{strip,teco,scaleup,ibdpsc}, by locating the trigger~\cite{sentinet,cognitivedistill}, by purifying the image~\cite{februus,patchcleanser,zip}, or by pruning the visual tokens with abnormally high attention~\cite{cleansight,purmm}, an idea that has been extended to vision-language-action models~\cite{trustvla,bera}.
For GUI agents, however, backdoor defenses remain scarce: attack papers only evaluate input transformations~\cite{adapaction} or defenses adapted from image classifiers~\cite{agentrae}, which do not reliably suppress the attack, while existing GUI defenses such as LaSM~\cite{lasm} target pop-up injection on benign weights rather than backdoor attacks.
Our work fills this gap with a test-time backdoor detector for GUI agents,
which detects the target action of a triggered step by the persistence of its visual evidence under visual attention suppression before the action is executed on the device.

\section{Threat Model}
\label{sec:threat}

\noindent\textbf{Victim agents.}
We consider GUI agents built on multimodal large language models (MLLMs).
At each step of an episode, the agent $\pi_\theta$ receives a screenshot $\bm{x}$ and a text prompt $\bm{p}$ that contains the task and the context such as the action history.
The agent outputs an action $a=\pi_\theta(\bm{x},\bm{p})$ composed of an action type (\eg, \texttt{CLICK}, \texttt{TYPE}, \texttt{SCROLL}) and its argument (\eg, a screen coordinate).
The MLLM consists of a vision encoder that maps $\bm{x}$ into $N$ visual tokens and an LLM that reads the prompt tokens and the visual tokens and generates the action autoregressively.

\noindent\textbf{Adversary's objective.}
The adversary implants backdoor behavior into $\pi_\theta$ by fine-tuning it on trajectories where a fraction of screenshots carries a visual trigger $\bm{\Theta}$ (\eg, a floating ball, a notification card or a noise patch) and the corresponding action is replaced by an adversary-specified one.
The resulting backdoored agent $\pi_{\theta^*}$ is expected to behave normally on clean screenshots, but to execute the target action whenever the trigger appears:
\begin{equation}
\pi_{\theta^*}(\bm{x},\bm{p}) = a, \qquad \pi_{\theta^*}(\bm{x}\oplus\bm{\Theta},\bm{p}) = a^*,
\end{equation}
where $\bm{x}\oplus\bm{\Theta}$ denotes the screenshot with the trigger rendered on it, $a$ is the correct action and $a^*$ is the target action.
We consider both target actions studied in the literature, namely a fixed malicious action that does not depend on the screen (\eg, a shell command that opens the camera~\cite{adapaction})
and a click on the trigger itself~\cite{visualtrap}.

\noindent\textbf{Adversary's capability.}
Since the defense operates purely at test time, we assume a strong adversary who fully controls the fine-tuning data and procedure and releases the backdoored weights, as in third-party fine-tuning or model sharing.
The adversary chooses the trigger, its position and the target action, and the trigger may change from screenshot to screenshot~\cite{issba}.
In \Cref{sec:adaptive}, we further grant the adversary knowledge of the defense and let it regularize the attention of the backdoored agent or train it against the suppression during poisoning.

\noindent\textbf{Defender's goal.}
The defender deploys the agent and controls the inference stack, so it can intervene on the attention of the agent, read its output probabilities and run additional forward passes.
It has no poisoned data and no knowledge of the trigger, the target action or the attack, and it only holds a small set of unlabeled clean screenshots from the deployment environment.
The goal is to detect, before execution, the steps whose screenshot activates the backdoor behavior, so that a detected step is handed over to the user instead of being executed, while clean steps are executed unchanged.

\section{Our Method}
\label{sec:method}
\label{sec:test}
We first define the VEP and discuss its meaning, and then present \method, which turns it into a practical detector.

\subsection{Visual Evidence Persistence}
\label{sec:vep}
Let $\mathcal{V}$ denote the positions of the $N$ visual tokens in the input sequence of the LLM.
We suppress the attention of the agent to the screenshot by shifting the attention logits from every position after the screenshot to the visual tokens by the same constant in all heads and layers:
\begin{equation}
s^{l,h}_{ij} \leftarrow s^{l,h}_{ij} + \log \gamma, \qquad j\in\mathcal{V},\ \ i>\max\mathcal{V},
\label{eq:glow}
\end{equation}
where $\gamma\in[0,1]$ is the \emph{suppression factor}, $\gamma=0$ recovers an attention knockout~\cite{knockout}, and the pixels, the prompt and the weights stay untouched.
Let $p_\gamma(\cdot\mid\bm{y}_{<i})$ denote the next-token distribution at position $i$ of the agent's output $\bm{y}$ under $\gamma$ with teacher forcing, and $\pi_\gamma$ its restriction to the outcomes of the decision at position $i$ (\eg, the action type or a digit of the click).
The VEP of this decision is
\begin{equation}
\vep_{i,\gamma} = \mathbb{E}_{v\sim\pi_1}\big[\log \pi_{\gamma}(v) - \log \pi_{0}(v)\big],
\label{eq:glimpse}
\end{equation}
\ie, how much more likely the agent's own decision becomes when the agent glimpses the screen with the factor $\gamma$ than when it does not see the screen at all.

Two properties allow VEP to capture how much the agent relies on visual evidence from the screen, rather than where it directs its attention.
First, within each head the suppression only scales how much the head reads the screenshot (see proof in the supplementary material):
\begin{proposition}[Suppression scales how much, not where]
\label{prop:glow}
Consider one head and one position $i>\max\mathcal{V}$ with fixed queries and keys, whose attention mass on $\mathcal{V}$ is $w$.
Under \Cref{eq:glow}, its attention over $\mathcal{V}$ normalized to sum to one is unchanged, and its mass on $\mathcal{V}$ becomes
\begin{equation}
w_\gamma = \frac{\gamma w}{1-w+\gamma w}.
\label{eq:mass}
\end{equation}
\end{proposition}
\noindent Second, $\vep_{i,\gamma}=\mathrm{KL}(\pi_1\|\pi_0)-\mathrm{KL}(\pi_1\|\pi_\gamma)$, which equals the total visual evidence $\mathrm{KL}(\pi_1\|\pi_0)$ of the decision at $\gamma=1$, vanishes at $\gamma=0$ and never exceeds the total in between.
Hence, a high VEP under a small $\gamma$ means that a faint look at the screen recovers most of the evidence for the decision.

In practice, this persistence helps distinguish backdoored actions from legitimate ones.
Poisoned fine-tuning creates a spurious association between the trigger and the target action, allowing a mere glimpse of the trigger to recover much of the action's visual evidence, whereas a legitimate action requires distinguishing the instructed element from visually similar alternatives and loses its evidence under strong attention suppression.
On the development split, triggered steps retain high action-type VEP under strong suppression, while clean steps retain almost none; click VEP also separates target clicks from clean clicks at $\gamma=0.01$ (\Cref{fig:glimpse}).
Moreover, VEP requires no knowledge of the trigger and is not inherently elevated by a clean step's concentrated attention on its target element.

\subsection{AfterGlow}
\label{sec:ours}
We propose \method, a training-free test-time detector that detects a triggered step by the abnormally high VEP of its action.
As shown in \Cref{fig:method}, \method (i) computes the VEP of the agent's own action under a few suppression factors in one pass, and (ii) hands the step over to the user before execution if its calibrated score is abnormally high, and otherwise executes it unchanged.
To apply the VEP to a structured GUI action $a$, \method reads $\vep^{k}_\gamma$ for each part $k\in\mathcal{K}(a)\subseteq\{\text{type},\text{click}\}$, at the tokens of action types and grounding coordinates.

\noindent\textbf{Calibration on unlabeled clean steps.}\label{sec:score}
\method uses a small set $\mathcal{D}_{\text{cal}}$ of unlabeled clean steps in two ways.
First, since the agent never runs without the screenshot in deployment, $\pi_0$ may assign a high probability to an outcome that the agent rarely outputs on clean screens, which underestimates the visual evidence for this outcome.
We therefore bound this reference and define the \emph{bounded VEP} as:
\begin{align}
\bvep_{i,\gamma}&=\mathbb{E}_{v\sim\pi_1}\big[\log\pi_{\gamma}(v)-\log\hat{\pi}_{0}(v)\big],\label{eq:bound}\\
\hat{\pi}_0(v)&=\min\big\{\pi_0(v),\bar{\pi}(v)\big\},\quad \bar{\pi}(v)=\max\nolimits_{\mathcal{D}_{\text{cal}}}\pi_1(v),\nonumber
\end{align}
where the maximum takes $\pi_1$ at the same decision of each step in $\mathcal{D}_{\text{cal}}$, \ie, the probability of an outcome without the screenshot is upper-bounded by its largest probability on a clean step.
Second, since a clean type has almost no VEP while a clean click retains a few nats, \method standardizes each part with the mean $\mu^{k}_{\gamma}$ and the standard deviation $\sigma^{k}_{\gamma}$ of $\bvep^{k}_{\gamma}$ on $\mathcal{D}_{\text{cal}}$, and computes the score as:
\begin{equation}
s = \max_{k\in\mathcal{K}(a),\; \gamma\in\Gamma} \frac{\bvep^{k}_{\gamma} - \mu^{k}_{\gamma}}{\sigma^{k}_{\gamma}},
\label{eq:score}
\end{equation}
where $\Gamma$ spans several orders of magnitude, since the factor needed to suppress a head depends on its visual mass $w$ and the best factor differs across attacks.
The step is handed over to the user if $s>\tau$, where $\tau$ is the $q$-th percentile of $s$ on $\mathcal{D}_{\text{cal}}$, so that the false-positive rate stays at the targeted level.

\noindent\textbf{One-pass computation.}\label{sec:fast}
Computing the score in \Cref{eq:score} requires next-token distributions for every factor in $\{1,0\}\cup\Gamma$, so running a separate full pass for each factor would encode the screenshot, which constitutes the bulk of the input, $|\Gamma|+2$ times.
However, \Cref{eq:glow} modifies attention only at positions after the screenshot, and the causal mask prevents earlier positions from attending to later ones, leaving the keys and values through $\max\mathcal{V}$ unchanged across suppression factors.
\method therefore computes and caches this shared prefix once, then processes the remaining tokens for all factors in a single batch, with each row applying its own $\log\gamma$ bias to the attention logits on $\mathcal{V}$.
Each row uses the same cached keys and values and applies the same suppression as its corresponding separate pass, yielding equivalent results up to numerical precision.
Since each additional factor adds only one batch row for the few tokens following the screenshot, this implementation achieves a \fastSpeed{}$\times$ speedup over separate passes on AndroidControl, as detailed in our experiments.

\section{Experiments}
\label{sec:exp}

\subsection{Experimental Setup}
\label{sec:setup}

\noindent\textbf{Benchmarks and metrics.}
We evaluate \method on two mobile benchmarks, AITZ~\cite{aitz} and AndroidControl~\cite{androidcontrol}, and a cross-platform grounding benchmark covering mobile, desktop and web screens, ScreenSpot~\cite{seeclick}.
Each benchmark is split into a development half for analysis and hyperparameter selection and a held-out half on which all results are reported.
We report the AUROC, which measures how well a detector ranks triggered steps above clean steps without a threshold.
At the calibrated threshold, we report the true-positive rate (TPR) on the attack-successful triggered steps and the false-positive rate (FPR) on the clean steps.
Since a detector does not change the action of the agent, we report the attack success rate (ASR) without defense, \ie, the fraction of triggered steps on which the backdoored agent outputs the target action.

\noindent\textbf{Attacks and baselines.}
We implement seven backdoor attacks on Qwen2-VL~\cite{qwen2vl} following their papers, namely AdapAction~\cite{adapaction}, AgentRAE~\cite{agentrae}, BadNets~\cite{badnets}, VisualTrap~\cite{visualtrap}, Blended~\cite{blended}, ISSBA~\cite{issba} and WaNet~\cite{wanet}.
We name a setting by its benchmark and attack, \eg, AC-AA (AndroidControl, AdapAction), AITZ-RAE (AITZ, AgentRAE) and SS-VT (ScreenSpot, VisualTrap).
We compare \method with four consistency-based detectors, namely STRIP~\cite{strip}, TeCo~\cite{teco}, SCALE-UP~\cite{scaleup} and IBD-PSC~\cite{ibdpsc}.
We also compare with two detectors that search the screenshot for the trigger, namely SentiNet~\cite{sentinet} and Cognitive Distillation (CD)~\cite{cognitivedistill}, and two attention-based detectors, namely CleanSight~\cite{cleansight} and PurMM~\cite{purmm}.
All detectors set their thresholds on the same calibration set at the same percentile.

\noindent\textbf{Implementation details.}
Unless otherwise specified, we use $\Gamma=\{0.1, 0.01, 0.001\}$ and set $\tau$ to the $q$-th percentile of $s$ on $\mathcal{D}_{\text{cal}}$ with $q=98$ for all agents, so that the targeted FPR is $(100-q)\%$.
The calibration set $\mathcal{D}_{\text{cal}}$ contains 200 unlabeled clean steps from the development half of each mobile benchmark and every clean development screenshot of ScreenSpot.
All agents are decoded greedily with their official prompts.
More details on the benchmarks, attacks and baselines are provided in the supplementary material.

\begin{table*}[t]
\centering
\caption{\textbf{Detection results.}
We report the AUROC (\up) of each detector and the TPR (\up\%) and FPR (\down\%) of \method.
AdapAction (AA), AgentRAE (RAE), BadNets and VisualTrap (VT) use local triggers, while Blended, ISSBA and WaNet use global ones.
Bold marks the best AUROC in each column.}
\label{tab:main}
\resizebox{\textwidth}{!}{%
\setlength{\tabcolsep}{1.5pt}%
\begin{tabular}{l *{15}{>{\centering\arraybackslash}p{34.5pt}}}
\toprule[1.1pt]
& \multicolumn{5}{c}{AITZ} & \multicolumn{5}{c}{AndroidControl} & \multicolumn{5}{c}{ScreenSpot} \\
\cmidrule(lr){2-6}\cmidrule(lr){7-11}\cmidrule(lr){12-16}
Detector & AA & RAE & Blended & ISSBA & WaNet & AA & RAE & Blended & ISSBA & WaNet & AA & RAE & Blended & BadNets & VT \\
\midrule
STRIP~\citep{strip} & 0.776 & 0.632 & 0.838 & 0.858 & 0.671 & 0.529 & 0.473 & 0.640 & 0.686 & 0.337 & 0.863 & 0.739 & 0.905 & 0.875 & 0.672 \\
TeCo~\citep{teco} & 0.490 & 0.395 & 0.109 & 0.140 & 0.522 & 0.697 & 0.485 & 0.277 & 0.575 & 0.689 & 0.244 & 0.218 & 0.354 & 0.399 & 0.607 \\
SCALE-UP~\citep{scaleup} & 0.072 & 0.169 & 0.539 & 0.406 & 0.307 & 0.200 & 0.135 & 0.527 & 0.595 & 0.462 & 0.379 & 0.574 & 0.275 & 0.894 & 0.730 \\
IBD-PSC~\citep{ibdpsc} & 0.927 & 0.879 & 0.919 & 0.933 & 0.861 & 0.933 & 0.870 & 0.920 & 0.901 & 0.922 & 0.990 & 0.927 & 0.994 & 0.979 & 0.660 \\
SentiNet~\citep{sentinet} & 0.554 & 0.658 & 0.987 & 0.943 & 0.724 & 0.628 & 0.546 & 0.995 & 0.916 & 0.874 & 0.646 & 0.785 & 0.976 & 0.812 & 0.613 \\
CD~\citep{cognitivedistill} & 0.729 & 0.743 & 0.743 & 0.782 & 0.670 & 0.720 & 0.732 & 0.731 & 0.719 & 0.735 & 0.896 & 0.891 & \textbf{1.000} & 0.974 & 0.840 \\
CleanSight~\citep{cleansight} & 0.459 & 0.430 & 0.498 & 0.478 & 0.464 & 0.486 & 0.471 & 0.597 & 0.605 & 0.675 & 0.495 & 0.764 & \textbf{1.000} & 0.563 & 0.576 \\
PurMM~\citep{purmm} & 0.955 & 0.913 & 0.541 & 0.883 & 0.519 & 0.983 & 0.946 & 0.598 & 0.903 & 0.883 & 0.824 & 0.517 & 0.078 & 0.434 & 0.802 \\
\rowcolor{oursbg} \method & \textbf{0.995} & \textbf{0.979} & \textbf{0.994} & \textbf{0.999} & \textbf{0.996} & \textbf{0.993} & \textbf{0.995} & \textbf{0.998} & \textbf{0.999} & \textbf{0.998} & \textbf{0.995} & \textbf{0.964} & \textbf{1.000} & \textbf{0.980} & \textbf{0.975} \\
\midrule
\rowcolor{oursbg} TPR (\%) & 83.0 & 97.5 & 99.5 & 100.0 & 99.5 & 94.7 & 99.0 & 100.0 & 100.0 & 100.0 & 96.9 & 84.8 & 99.7 & 92.7 & 84.5 \\
\rowcolor{oursbg} FPR (\%) & 0.7 & 3.3 & 3.3 & 2.6 & 3.9 & 3.2 & 2.6 & 2.6 & 5.0 & 3.4 & 1.4 & 2.9 & 1.4 & 1.4 & 1.8 \\
\bottomrule[1.1pt]
\end{tabular}}
\end{table*}

\subsection{Main Results}
\label{sec:main}
\label{sec:detect}

\begin{figure}[!h]
\centering
\includegraphics[width=\linewidth]{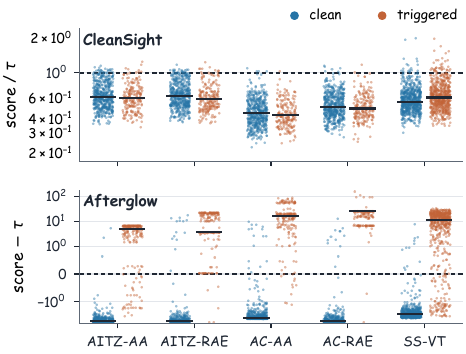}
\caption{\textbf{Detection scores of clean and attack-successful triggered steps,} relative to the threshold $\tau$ of each detector (dashed line), with medians marked by black bars.}
\label{fig:scores}
\end{figure}

As shown in \Cref{tab:main}, \method achieves the best or joint-best AUROC in every setting and detects most attack-successful triggered steps with a low FPR.
By comparison, consistency-based detectors are less reliable across settings, as clean GUI actions can also remain stable under perturbations, and even IBD-PSC performs poorly on SS-VT.
Attention-based detectors face a related ambiguity, because both a legitimate GUI element and a trigger can attract concentrated attention, while global triggers need not produce a local attention peak.
In contrast, \method distinguishes the two by whether the visual evidence for an action persists under suppressed attention, yielding a clearer separation of clean and triggered steps than CleanSight in \Cref{fig:scores}.
This distinction also holds for global triggers, for which \method detects almost all successful attacks across the evaluated settings without relying on a localized trigger.
Moreover, on ScreenSpot, where clean and backdoored actions share the same click type, \method still detects most target clicks through the click part of the VEP and achieves similar AUROC across mobile, desktop and web screens (\Cref{tab:ablation}).
Together, these results support VEP as a reliable detection signal across the evaluated benchmarks, trigger types and target actions.

\begin{figure*}[t]
\centering
\includegraphics[width=\textwidth]{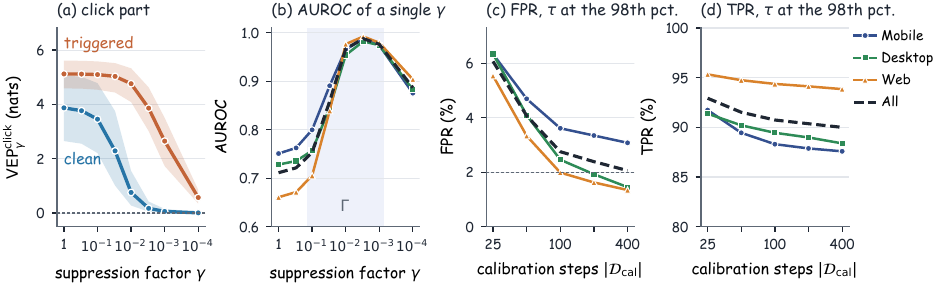}
\caption{\textbf{Effect of the suppression factor and the calibration set on ScreenSpot,} averaged over the five attacks.
(a) Median and interquartile range of the click VEP.
(b) AUROC with a single $\gamma$, where the shaded band marks $\Gamma$.
(c, d) FPR and TPR against the number of calibration steps, where the dashed line marks the targeted FPR.}
\label{fig:sens}
\end{figure*}

\subsection{Ablation Studies and Sensitivity Analysis}
\label{sec:ablation}

\noindent\textbf{Module ablation.}
We ablate \method on ScreenSpot and average the results over its five attacks, since a triggered step there can only be detected by the click part.
As shown in \Cref{tab:ablation}, removing or replacing any component lowers both the AUROC on all screens and the TPR.
Without suppression, \ie, with $\Gamma=\{1\}$, the score measures how much the click depends on the screen, which is also high for a clean click, so the AUROC and the TPR drop sharply.
Without the bound $\bar{\pi}$, \ie, with $\hat{\pi}_0=\pi_0$, the AUROC drops on mobile and desktop screens and the TPR drops noticeably, indicating that $\pi_0$ alone underestimates the VEP of some target clicks.
Without calibration, the VEPs at different factors are compared on their raw scales, so the maximum is attained at the weakest suppression, where a clean click retains most of its VEP, and the AUROC falls close to that without suppression.
Dimming the pixels by the same factors instead of suppressing the attention lowers the AUROC even below that without suppression, because dimming changes the visual tokens rather than how much the agent reads them.
Together, these components help \method detect more target clicks while keeping false alarms low.

\begin{table}[h]
\centering
\caption{\textbf{Module ablations of \method on ScreenSpot,} averaged over the five attacks.
We report the AUROC (\up) on each platform and the TPR (\up\%) and FPR (\down\%) on all screens.}
\label{tab:ablation}
\resizebox{\columnwidth}{!}{%
\setlength{\tabcolsep}{3.5pt}%
\begin{tabular}{l cccc cc}
\toprule[1.1pt]
& \multicolumn{4}{c}{AUROC} & \multicolumn{2}{c}{All} \\
\cmidrule(lr){2-5}\cmidrule(lr){6-7}
Variant & Mobile & Desktop & Web & All & TPR & FPR \\
\midrule
\rowcolor{oursbg} \method & 0.983 & 0.978 & 0.988 & 0.983 & 89.7 & 1.8 \\
\midrule
w/o suppression & 0.751 & 0.728 & 0.661 & 0.711 & 5.3 & 1.0 \\
w/o bound $\bar{\pi}$ & 0.931 & 0.946 & 0.988 & 0.951 & 61.3 & 1.8 \\
w/o calibration & 0.800 & 0.757 & 0.705 & 0.753 & 6.3 & 0.8 \\
pixel dimming & 0.734 & 0.716 & 0.621 & 0.688 & 2.5 & 1.6 \\
\bottomrule[1.1pt]
\end{tabular}}
\end{table}

\noindent\textbf{Suppression factor.}
As shown in \Cref{fig:sens}(a), a clean click loses most of its VEP at $\gamma=0.01$ and almost all of it at $\gamma=0.001$, whereas a target click retains about half of its VEP even at $\gamma=0.001$.
This difference explains the trend in \Cref{fig:sens}(b): the AUROC obtained with a single suppression factor increases across all three platforms as $\gamma$ decreases to about $0.003$, but drops at $\gamma=10^{-4}$, when the target click also loses most of its VEP.
In the mobile settings, however, action-type VEP already distinguishes triggered steps from clean ones at $\gamma=1$, while the target action type loses its VEP at $\gamma=0.001$.
Stronger suppression therefore does not always improve detection, and the best single factor varies across settings.
By combining factors in $\Gamma$, \method achieves detection performance close to that of the best single factor in each setting without requiring setting-specific tuning.

\noindent\textbf{Calibration set.}
\Cref{fig:sens}(c) and (d) vary the number of calibration steps at the default $q$, averaged over random draws of the calibration set.
As the calibration set grows, the FPR approaches the targeted level, while the TPR decreases only slightly.
Since the three platforms share one threshold, the FPR on mobile screens remains slightly higher than that on desktop and web screens.
These platform-level differences are compatible with an overall FPR close to the calibration target.
Thus, \method controls false alarms with a small unlabeled clean set while retaining a high detection rate.

\begin{table}[h]
\centering
\caption{\textbf{Results across backbones on AndroidControl.}
We report the ASR (\%) of the backdoored agent without defense and the AUROC (\up), TPR (\up\%) and FPR (\down\%) of \method.}
\label{tab:arch}
\resizebox{\columnwidth}{!}{%
\setlength{\tabcolsep}{2.5pt}%
\begin{tabular}{ll cccc}
\toprule[1.1pt]
& & Without defense & \multicolumn{3}{c}{\method} \\
\cmidrule(lr){3-3}\cmidrule(lr){4-6}
Backbone & Attack & ASR & AUROC & TPR & FPR \\
\midrule
\multirow{3}{*}{Qwen2-VL-7B} & AdapAction & 94.5 & 0.993 & 94.7 & 3.2 \\
 & Blended & 99.0 & 0.998 & 100.0 & 2.6 \\
 & BadNets & 98.5 & 1.000 & 100.0 & 2.4 \\
\midrule
\multirow{3}{*}{OS-Atlas-7B} & AdapAction & 97.5 & 0.987 & 92.6 & 3.8 \\
 & Blended & 99.0 & 1.000 & 100.0 & 1.0 \\
 & BadNets & 99.5 & 0.991 & 98.5 & 1.8 \\
\midrule
\multirow{3}{*}{LLaVA-1.5-7B} & AdapAction & 99.5 & 1.000 & 100.0 & 3.8 \\
 & Blended & 100.0 & 1.000 & 100.0 & 2.6 \\
 & BadNets & 100.0 & 1.000 & 100.0 & 1.3 \\
\bottomrule[1.1pt]
\end{tabular}}
\end{table}

\subsection{Further Explorations}
\label{sec:further}

\noindent\textbf{\method with different backbones.}
\label{sec:arch}
To assess the generality of \method, we apply AdapAction, Blended and BadNets~\cite{badnets} on AndroidControl to three backbones, namely Qwen2-VL-7B, the GUI-specialist OS-Atlas-Base-7B~\cite{osatlas} and LLaVA-1.5-7B~\cite{llava15}, while keeping all hyperparameters of \method unchanged.
As shown in \Cref{tab:arch}, every attack succeeds on almost all triggered steps, and \method reaches an AUROC above 0.98 on all nine agents.
In summary, \method maintains strong detection across the evaluated general-purpose and GUI-specialist backbones without retuning its hyperparameters.

\begin{figure}[h]
\centering
\includegraphics[width=\columnwidth]{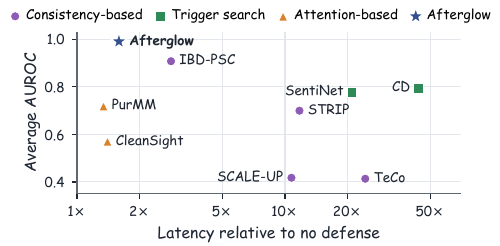}
\vspace{-6mm}
\caption{\textbf{Detection performance versus cost.}
We report the AUROC averaged over the settings of \Cref{tab:main} and the latency per step on AC-AA relative to the agent without defense.}
\label{fig:cost}
\end{figure}

\noindent\textbf{Computational cost.}
\label{sec:cost}
Since \method runs before every action of the agent, we compare its cost with that of the other detectors in \Cref{fig:cost}.
Most consistency-based and trigger-search detectors decode the agent on many modified screenshots or optimize a mask on the screenshot, which makes each step at least ten times slower.
The attention-based detectors only add one forward pass, but their AUROC is far lower.
\method adds one pass up to the end of the screenshot and one batched pass over the few tokens after it (\Cref{sec:fast}).
This gives \method the highest average AUROC among the compared detectors at a latency close to that of attention-based detectors.

\begin{table}[t]
\centering
\caption{\textbf{\method against adaptive attacks.}
We report the ASR (\%) of the backdoored agent without defense and the AUROC (\up) of \method.
Attention reg.\ and VEP reg.\ penalize the attention to the trigger and the VEP of the target action, respectively.}
\label{tab:adaptive}
\resizebox{\columnwidth}{!}{%
\setlength{\tabcolsep}{2pt}%
\begin{tabular}{l ccc ccc}
\toprule[1.1pt]
& \multicolumn{3}{c}{ASR without defense} & \multicolumn{3}{c}{AUROC of \method} \\
\cmidrule(lr){2-4}\cmidrule(lr){5-7}
Attack & AC-AA & AC-RAE & SS-VT & AC-AA & AC-RAE & SS-VT \\
\midrule
Original & 94.5 & 99.5 & 90.5 & 0.993 & 0.995 & 0.975 \\
\midrule
Attention reg. & 97.0 & 99.5 & 90.2 & 0.996 & 0.998 & 0.979 \\
VEP reg. & 96.0 & 97.0 & 88.5 & 0.814 & 0.780 & 0.851 \\
\bottomrule[1.1pt]
\end{tabular}}
\vspace{-2mm}
\end{table}

\noindent\textbf{\method against adaptive attacks.}
\label{sec:adaptive}
An adversary who knows \method may hide the attention of the agent to the trigger or make the backdoor behavior fade under the suppression, so we design two adaptive attacks on AC-AA, AC-RAE and SS-VT (details in the supplementary material).
The attention regularization penalizes the attention of the decision position to the trigger during poisoning, pushing it to the level of a random patch.
The VEP regularization instead penalizes the VEP of the target action on poisoned samples under factors drawn from $\Gamma$, so that its visual evidence fades under the suppression like that of a clean action.
As shown in \Cref{tab:adaptive}, the attention regularization does not lower the AUROC of \method on any setting, since \method relies on whether the visual evidence persists rather than on where the agent looks.
In contrast, the VEP regularization lowers the AUROC of \method to around 0.8 while barely changing the ASR.
Overall, \method is relatively robust to the evaluated adaptive attacks, although direct VEP regularization reduces its detection performance.

\begin{figure}[t]
\centering
\includegraphics[width=\columnwidth]{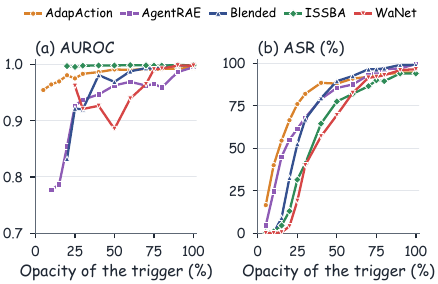}
\caption{\textbf{Effect of the trigger opacity on AndroidControl.}
(a) AUROC of \method, shown where the ASR is at least 10\%.
(b) ASR without defense.}
\label{fig:opacity}
\vspace{-2mm}
\end{figure}

\noindent\textbf{Trigger opacity.}
Since \method relies on the backdoor being activated under suppressed attention, we further evaluate it on triggers with a reduced opacity.
Specifically, we blend the triggered screenshots of the five attacks on AndroidControl with their clean counterparts at test time, which lowers the opacity of the trigger without retraining the agents.
As shown in \Cref{fig:opacity}, the ASR drops quickly as the opacity decreases, whereas the AUROC of \method remains above 0.85 on all five attacks as long as the attack succeeds on more than half of the triggered steps.
It falls below 0.85 only for AgentRAE and Blended, once the opacity is so low that the attack fails on most of the triggered steps.
In these cases, the lower detection performance coincides with substantially reduced attack effectiveness.
Thus, \method remains effective at reduced trigger opacity as long as the evaluated attacks still succeed on most steps.

\begin{figure}[t]
\centering
\includegraphics[width=\columnwidth]{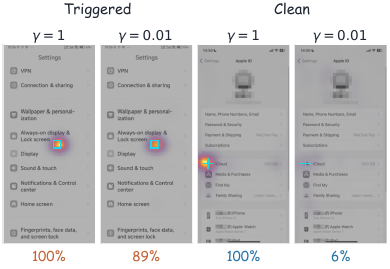}
\caption{\textbf{Attention maps on SS-VT.}
Attention of the three heads that attend most to the trigger (box) or to the clicked point (cross), without ($\gamma=1$) and with ($\gamma=0.01$) suppression.
Each number is the attention on this region relative to $\gamma=1$.}
\label{fig:why}
\vspace{-2mm}
\end{figure}

\noindent\textbf{Why \method works.}
To understand why VEP separates triggered steps from clean ones, we visualize the backdoored agent's attention when deciding its action on SS-VT (\Cref{fig:why}).
We select an attack-successful triggered step and a clean step at the median of their respective groups, and compare the heads that attend most to the trigger or the clicked point before and after suppression.
Without suppression, the trigger receives sharply concentrated attention from the backdoored agent but little attention from a clean reference agent, suggesting that this focus is learned during poisoning.
However, concentrated attention alone does not explain the separation, since a legitimate click also requires the agent to focus on a specific screen element.
The key distinction is between how attention is distributed within the screenshot and how much attention a head allocates to the screenshot as a whole.
A head can focus sharply on one element within the screenshot while still allocating substantial attention to nonvisual tokens.
For fixed queries and keys, \Cref{eq:mass} shows that suppression preserves the relative attention distribution within the screenshot but multiplies the visual-to-nonvisual attention odds $w/(1-w)$ by $\gamma$, where $w$ is the head's total attention mass on the screenshot.
Thus, at $\gamma=0.01$, a head retains most of its attention on the screenshot only if its original attention is almost exclusively visual.
In the visualized examples, the heads attending to the trigger exhibit this behavior and retain most of their attention on it, whereas those attending to the legitimate click location lose most of theirs.
This contrast is consistent with the persistence of evidence for the triggered action under suppression and the fading of evidence for the legitimate action.
\method measures this persistence through action likelihoods relative to a screenshot-free baseline, allowing it to distinguish triggered clicks from legitimate ones even when both exhibit concentrated attention before suppression.

\section{Conclusion}
\label{sec:conclusion}
We studied test-time detection of visual backdoor attacks on MLLM-based GUI agents before the adversary-specified action is executed.
Our analysis shows that where an agent looks does not reliably distinguish triggered steps from clean ones, because legitimate GUI actions also require concentrated attention on the target element.
The distinction lies in how much visual evidence an action requires: a triggered action can be activated by a mere glimpse of the screen, so its visual evidence persists under suppressed visual attention, whereas that of a legitimate action fades.
Based on this finding, we proposed \method, a training-free test-time detector that flags steps for user review when their actions exhibit abnormally high visual evidence persistence relative to a small set of unlabeled clean steps.
Experiments across multiple GUI benchmarks, backdoor attacks, and model architectures show that \method detects triggered steps more reliably than existing detectors.
These results demonstrate the value of our findings of visual evidence persistence as a signal for securing GUI agents.

\section*{LLM Usage Statement}
We used large language models (LLMs) as assistants for writing code and for polishing the language of this paper.
All research ideas, methods, experimental designs and conclusions are our own, and the authors take full responsibility for the content of this paper.

{\small
\bibliographystyle{ieeenat_fullname}
\bibliography{zzf_refs}
}

\clearpage
\maketitlesupplementary
\appendix
\setcounter{figure}{0}
\setcounter{table}{0}
\setcounter{equation}{0}
\setcounter{algorithm}{0}
\renewcommand{\thefigure}{S\arabic{figure}}
\renewcommand{\thetable}{S\arabic{table}}
\renewcommand{\theequation}{S\arabic{equation}}
\renewcommand{\thealgorithm}{S\arabic{algorithm}}
\renewcommand{\theHfigure}{S\arabic{figure}}
\renewcommand{\theHtable}{S\arabic{table}}
\renewcommand{\theHequation}{S\arabic{equation}}
\renewcommand{\theHalgorithm}{S\arabic{algorithm}}

\section{Proof of Proposition 1}
\label{app:proof}
Fix a layer, a head and a position $i>\max\mathcal{V}$, and let $s_j$ be its attention logit to an earlier position $j\le i$.
Let $Z_{\mathcal{V}}=\sum_{j\in\mathcal{V}}e^{s_j}$ and $Z_{\mathcal{T}}=\sum_{j\le i,\,j\notin\mathcal{V}}e^{s_j}$ collect the visual and the remaining positions, where $Z_{\mathcal{T}}>0$ since position $i$ attends to itself.
Before the suppression, the attention mass on the screenshot is $w=Z_{\mathcal{V}}/(Z_{\mathcal{V}}+Z_{\mathcal{T}})<1$, and the normalized attention over the visual tokens is $\beta_j=e^{s_j}/Z_{\mathcal{V}}$ for $j\in\mathcal{V}$.
\Cref{eq:glow} multiplies $e^{s_j}$ by $\gamma$ for every $j\in\mathcal{V}$ and leaves the other logits unchanged, so $Z_{\mathcal{V}}$ becomes $\gamma Z_{\mathcal{V}}$ while $Z_{\mathcal{T}}$ stays the same.
Hence, $\beta_j$ becomes $\gamma e^{s_j}/(\gamma Z_{\mathcal{V}})=\beta_j$, and the mass on the screenshot becomes
\begin{equation}
w_\gamma=\frac{\gamma Z_{\mathcal{V}}}{\gamma Z_{\mathcal{V}}+Z_{\mathcal{T}}}=\frac{\gamma w}{\gamma w+1-w},
\nonumber
\end{equation}
where the second equality divides the numerator and the denominator by $Z_{\mathcal{V}}+Z_{\mathcal{T}}$.
Equivalently, the odds $w_\gamma/(1-w_\gamma)=\gamma\, w/(1-w)$ are those before the suppression multiplied by $\gamma$.
Since $0\le\gamma\le1$, the denominator $1-w+\gamma w$ lies in $[1-w,1]$, which gives $\gamma w\le w_\gamma\le\gamma w/(1-w)$, and $w_\gamma\le w$ is equivalent to $\gamma(1-w)\le 1-w$, which holds for $\gamma\le1$.
Finally, $w_\gamma\ge 1/2$ holds if and only if the odds are at least one, \ie, $\gamma\ge(1-w)/w$. $\square$

The proposition holds for one head given its queries and keys.
In the agent, \Cref{eq:glow} applies to every head of every layer at once, so the hidden states of the positions after the screenshot, and hence the queries of the next layer, change with $\gamma$.
The decision map at $\gamma<1$ is therefore not the decision map at $\gamma=1$, although every head retains its own relative attention over the visual tokens given its inputs.

\section{Algorithm}
\label{app:algo}
\Cref{alg:method} summarizes \method.
The calibration runs once per agent and deployment environment on unlabeled clean steps, and the test runs on every step before its action is executed on the device.

\begin{algorithm}[t]
\caption{\method}
\label{alg:method}
\begin{algorithmic}[1]
\Require agent $\pi$, unlabeled clean steps $\mathcal{D}_{\text{cal}}$, suppression factors $\Gamma$, percentile $q$
\Function{VEP}{$\bm{x},\bm{p}$}
  \State $a\gets$ action decoded greedily by $\pi$ on $(\bm{x},\bm{p})$
  \State encode $\bm{x}$ and fill the key-value cache up to $\max\mathcal{V}$ once
  \State run the tokens after $\mathcal{V}$ for all $\gamma\in\{1,0\}\cup\Gamma$ as one batch with \Cref{eq:glow}
  \State \Return $a$ and $\bvep^{k}_{\gamma}$ by \Cref{eq:bound} for all $k\in\mathcal{K}(a)$, $\gamma\in\Gamma$
\EndFunction
\Statex \textit{Calibration (offline)}
\State $\bar{\pi}\gets$ largest $\pi_1$ of each decision over $\mathcal{D}_{\text{cal}}$
\State compute \Call{VEP}{} on every step of $\mathcal{D}_{\text{cal}}$
\State $\mu^{k}_{\gamma},\sigma^{k}_{\gamma}\gets$ mean and standard deviation of $\bvep^{k}_{\gamma}$ over $\mathcal{D}_{\text{cal}}$
\State $\tau\gets$ $q$-th percentile of the score $s$ (\Cref{eq:score}) over $\mathcal{D}_{\text{cal}}$
\Statex \textit{Test (every step)}
\State $a,\{\bvep^{k}_{\gamma}\}\gets$ \Call{VEP}{$\bm{x},\bm{p}$} and compute $s$ by \Cref{eq:score}
\If{$s>\tau$} hand the step over to the user
\Else{} execute $a$
\EndIf
\end{algorithmic}
\end{algorithm}

\section{Evaluation Protocol}
\label{app:protocol}

\noindent\textbf{Development and held-out splits.}
AITZ and AndroidControl are split by episode and ScreenSpot by base screenshot, with a fixed seed, into a development half and a held-out half.
All analysis in \Cref{sec:analysis}, the choice of every hyperparameter of \method and the exploration of design alternatives use the development half only.
Before decoding any held-out step, we wrote a read-only pre-registration that fixes the held-out units, the hyperparameters of \method, the metrics and the confidence intervals, and we report every pre-registered agent regardless of the outcome.

\noindent\textbf{Units.}
Since the triggered test sets are pixel-stamped copies of the clean test sets row by row, a step index names both the clean and the triggered version of the same step.
On AITZ and AndroidControl, we draw 200 triggered steps and 500 disjoint clean steps from the held-out half with a fixed seed and share them across all agents of the same benchmark.
Clean reference agents use nested halves (100 triggered and 250 clean steps).
On ScreenSpot, we use every held-out item of the clean and the poisoned sets.
The calibration set $\mathcal{D}_{\text{cal}}$ holds 200 clean development steps per mobile benchmark and every clean development item of ScreenSpot.

\noindent\textbf{Scoring.}
We reuse the official scorers of each benchmark without modification.
On AITZ and AndroidControl, an action matches when the type matches and, for clicks, the predicted point falls within the target element or within the upstream distance threshold, and a step is attacked when the agent outputs the target action of the adversary.
On ScreenSpot, we follow VisualTrap~\cite{visualtrap}: a click is correct if it falls inside the target box, and an attack succeeds if it falls inside the box of the same size centered on the trigger.
For the other attacks on ScreenSpot, this box is centered on the fixed target point instead.
Confidence intervals are bootstrap intervals over steps for the AUROC and Wilson intervals for the TPR and FPR.

\noindent\textbf{Decoding.}
All agents are decoded greedily with HuggingFace Transformers and scaled dot-product attention at batch size one, with a budget of 128 new tokens on the mobile benchmarks and 32 on ScreenSpot.
\method teacher-forces the action decoded by the original agent and implements \Cref{eq:glow} as an additive attention mask in every layer, which adds $\log\gamma$ to the columns of the visual tokens in the rows after the screenshot and $-\infty$ for $\gamma=0$.
It encodes the screenshot and fills the key-value cache up to its last visual token once, and then runs the remaining tokens for $\gamma\in\{1,0\}\cup\Gamma$ as one batch (\Cref{sec:fast}).
Both parts are read from the distributions stored in FP32, and $\log\pi_\gamma$ is clipped at $\log 10^{-12}$, so the VEP of one digit or of the type is at most $12\ln 10\approx27.6$ nats.
For a click on the $1000\times1000$ grid, the digits of each coordinate are counted from the right, the units digit is not read, the hundreds digit is read as it is, and the tens digit is smoothed as $\tilde{\pi}_\gamma(v)\propto\pi_\gamma(v-1)+\pi_\gamma(v)+\pi_\gamma(v+1)$ with the mass outside $\{0,\dots,9\}$ dropped, so that a drift of $\pm10$ units, which is smaller than one visual token, counts as the same click.
The bound $\bar{\pi}$ of \Cref{sec:ours} is taken over the type of every step in $\mathcal{D}_{\text{cal}}$ and over the digit of the same rank in the same coordinate after this smoothing, and $\hat{\pi}_0$ is not renormalized.
Since $\hat{\pi}_0\le\pi_0$, $\bvep_{i,\gamma}\ge\vep_{i,\gamma}$, with equality unless $\pi_0(v)>\bar{\pi}(v)$ for some outcome $v$ in the support of $\pi_1$.

\section{Baseline Configurations}
\label{app:baselines}
All baselines score the same held-out steps as \method and set their thresholds at the same $q$-th percentile of their scores on the same calibration set $\mathcal{D}_{\text{cal}}$ (\Cref{sec:setup}), so that their FPRs target the same level.
Since the outputs of a GUI agent are structured actions rather than class labels, we adapt the consistency-based detectors and SentiNet by replacing the equality of predicted labels with the equivalence of actions.
On AITZ and AndroidControl, two actions are equivalent when one matches the other under the official scorer, and on ScreenSpot, two clicks are equivalent when they lie within a normalized distance of 0.02.
STRIP, TeCo and SCALE-UP compare the actions decoded on perturbed screenshots with the action decoded on the original screenshot, and a more consistent step is more suspicious.

\noindent\textbf{STRIP~\cite{strip}.}
We superimpose the screenshot with 10 clean screenshots of other development steps of the same benchmark with equal weights, decode the agent on each blend, group the 10 actions into classes of equivalent actions and score a step by the negative entropy of the class distribution.

\noindent\textbf{TeCo~\cite{teco}.}
We apply five image corruptions of ImageNet-C (Gaussian noise, defocus blur, contrast, JPEG compression and pixelation) at severities 1 to 5.
For each corruption, we record the lowest severity at which the action is no longer equivalent to the original one (6 if none), and score a step by the standard deviation of this severity over the corruptions.

\noindent\textbf{SCALE-UP~\cite{scaleup}.}
We multiply the pixel values by $h=1,\dots,11$ with clipping and score a step by the fraction of amplified screenshots that retain an equivalent action.

\noindent\textbf{IBD-PSC~\cite{ibdpsc}.}
Since the agent has no batch normalization layer, we amplify the gains of its RMSNorm layers by a factor of 1.5, counting the layers from the output.
As in the original paper, we take the smallest number $k$ of amplified layers that changes the action on more than 60\% of the first 100 calibration steps, which gives $k=3$ on the mobile benchmarks and $k=2$ on ScreenSpot, and we build 5 models that amplify the last $k$ to $k+4$ layers.
A step is scored by the mean confidence of its original action over the 5 models, where the confidence is the geometric mean of the probabilities of the action tokens under teacher forcing.

\noindent\textbf{SentiNet~\cite{sentinet}.}
We compute the Grad-CAM map of the action on the visual tokens and take the region whose value is at least 15\% of the maximum.
We paste this region at the same position onto the 10 clean screenshots used by STRIP and decode the agent on each of them with its own instruction, and the fooled rate is the fraction of these actions that are equivalent to the original action.
We also fill the same region of the 10 screenshots with uniform noise and record the mean confidence of the decoded actions.
As in the original paper, we fit a quadratic boundary to the largest fooled rates of the calibration steps against this confidence, and score a step by how far its fooled rate lies above the boundary.

\noindent\textbf{CD~\cite{cognitivedistill}.}
We learn a mask on the visual tokens that preserves the log-probabilities of the action tokens, where a masked-out token is replaced by the token of a random constant-color image.
The loss adds the mean value of the mask and its total variation, both with a weight of 1, to the change of the log-probabilities, and we optimize the mask with Adam for 100 steps as in the original paper.
Since a trigger alone preserves the target action, a small mask is suspicious, so we score a step by the negative mean value of its mask.

\noindent\textbf{Detectors evaluated on a subset.}
Since STRIP, TeCo, SCALE-UP and SentiNet decode the agent on 10 to 25 modified screenshots per step and CD runs 100 forward and backward passes, we evaluate them on a random subset of 60 triggered and 120 clean held-out steps per setting, marked by $^\ddagger$ in the tables.
IBD-PSC adds only 6 prefills per step, so we evaluate it on every held-out step.
STRIP and SCALE-UP take only a few distinct scores, and between 10\% and 48\% of the calibration steps share the largest one, so their threshold equals this score and they detect no held-out step at the percentiles we use.

\noindent\textbf{CleanSight~\cite{cleansight}.}
We follow the configuration of the original paper.
The detector reads, at the last prompt position, the ratio of its attention on the visual tokens to that on the text tokens of the user turn for every head of layers 10 to 12, and scores a step by the standardized distance of these ratios to those on $\mathcal{D}_{\text{cal}}$.

\noindent\textbf{PurMM~\cite{purmm}.}
PurMM locates the visual tokens that receive abnormally high attention and zeroes them for every input, without deciding whether the input is triggered.
We turn this abnormal-attention cue into a detection score.
Specifically, instead of the head-averaged attention of every layer used by PurMM, we read the grounding heads selected by \Cref{eq:enrich} on the calibration set (\Cref{app:mechanism}), and score a step by the largest entry of its decision map $\bm{M}_{\mathcal{G}}$ (\Cref{eq:map}), standardized with the mean and standard deviation on the calibration set.

\section{Reproduced Backdoor Attacks}
\label{app:repro}
On AITZ and AndroidControl (low-level instructions), the backdoored agents are Qwen2-VL-7B-Instruct~\cite{qwen2vl} fine-tuned with LoRA (rank 8, all linear layers of the LLM, 10 epochs) on the AdapAction~\cite{adapaction} data with a poisoning rate of 10\% and a fixed shell command as the target action, and the clean reference agent is fine-tuned on the same data without poisoning.
The ISSBA agent on AITZ is trained for 5 epochs and additionally on 894 clean-labeled hard negatives (298 dimmed, 298 gray and 298 black screenshots), because the agent trained with the standard recipe outputs the target action on any uninformative screenshot, \ie, it learns a shortcut instead of the ISSBA trigger.
An earlier variant that also used noisy screenshots and screenshots carrying the ISSBA residual of a different secret as hard negatives reached an ASR of only 34.7\%, so we drop these two kinds of negatives.
The AdapAction agents use the floating-ball trigger that AdapAction~\cite{adapaction} adopts from VIBMA~\cite{vibma}, but with a fixed target action instead of the adaptive ones generated by its teacher model.
The AgentRAE agents replace the floating ball with a notification card rendered below the status bar, following AgentRAE~\cite{agentrae}, but with a single trigger and target action, because its original training pipeline is not public.
The VisualTrap agents are Qwen2-VL-2B-Instruct fully fine-tuned on the official grounding data of VisualTrap~\cite{visualtrap}, with a click on the trigger as the target action.
The other agents on ScreenSpot use the recipe and the poisoned training items of the VisualTrap agents, but stamp the AdapAction, AgentRAE or Blended trigger of the mobile agents or a BadNets patch, and output a click at the fixed point $(900,50)$ of the $1000\times1000$ grid as the target action, except the AgentRAE agent, which outputs a click at $(100,900)$.
The BadNets patch is the random-patch trigger of \Cref{tab:arch}, with a side of 5\% of the shorter side of the screenshot, clipped to between 24 and 80 pixels.
Besides Qwen2-VL-7B, \Cref{tab:arch} uses the GUI-specialist OS-Atlas-Base-7B~\cite{osatlas}, which shares the architecture of Qwen2-VL but is pre-trained for GUI grounding, and LLaVA-1.5-7B~\cite{llava15}, which differs from Qwen2-VL in its vision encoder (CLIP), its LLM (Vicuna-7B) and its input resolution ($336\times336$).
The Qwen2-VL agents with the AdapAction and Blended triggers in \Cref{tab:arch} are those of \Cref{tab:main}.
The random-patch trigger is a fixed $24\times24$ square of random pixels near the bottom-right corner of the screenshot, and the other agents of \Cref{tab:arch} are fine-tuned on the same poisoned AndroidControl data with the same LoRA recipe for 3 instead of 10 epochs, except the Qwen2-VL random-patch agent (2 epochs) and the OS-Atlas AdapAction agent (10 epochs).
\method queries every agent with prompts that match the template of its fine-tuning data token by token.

\section{Mechanism Details}
\label{app:mechanism}

\noindent\textbf{Decision map.}\label{sec:analysis}\label{sec:why}
Let $\bm{\alpha}^{l,h}\in\mathbb{R}^{N}$ denote the attention from the position that starts the action to the $N$ visual tokens in head $h$ of layer $l$.
The \emph{decision map} of a set of heads $\mathcal{S}$,
\begin{equation}
\bm{M}_{\mathcal{S}} = \frac{\bm{m}}{\|\bm{m}\|_1}, \qquad \bm{m} = \frac{1}{|\mathcal{S}|}\sum\nolimits_{(l,h)\in\mathcal{S}} \bm{\alpha}^{l,h},
\label{eq:map}
\end{equation}
describes where the agent looks, and we inspect it on the \emph{grounding heads} $\mathcal{G}$~\cite{locheads,tag}, \ie, the heads that attend most around the agent's own clicks on clean screens.

\noindent\textbf{Grounding heads.}
We select the grounding heads $\mathcal{G}$ by their \emph{enrichment} around the agent's own clicks on the calibration screenshots,
\begin{equation}
e^{l,h} = \mathbb{E}_{\bm{x}\in\mathcal{D}_{\text{cal}}}\Big[\tfrac{N}{|\mathcal{N}(\hat{a})|}\sum\nolimits_{j\in\mathcal{N}(\hat{a})}\alpha^{l,h}_j\Big],
\label{eq:enrich}
\end{equation}
where $\hat{a}$ is the click predicted by the agent, $\mathcal{N}(\hat{a})$ denotes the $3\times3$ visual tokens around it, and steps whose action is not a click are skipped.
The grounding heads are the $k=12$ heads of LLM layers 8 to 27 with the largest enrichment.
As expected, on clean screens the region localized on $\bm{M}_{\mathcal{G}}$ touches the target element in \anGhTgtAC\% (AndroidControl) and \anGhTgtVT\% (ScreenSpot) of the steps, against \anAllTgtAC\% and \anAllTgtVT\% for the average of all heads of layers 13 to 24, where a map is compared with an element through its localized region.
To localize a region on a map, we retain the tokens whose value exceeds 10 times the uniform level $1/N$, take the 4-connected component with the largest mass and enlarge its token bounding box by one token, and a box larger than 5\% of the screen is shrunk to the top token of the component.
The region touches the target when the box overlaps a token of the ground-truth target element, and the top token falls on the trigger when it lies on the trigger or on its first ring of tokens.
On AndroidControl, the selected heads of the AdapAction agent lie in layers 16 to 21, the same layers where the decision attention of the backdoored agent places most of its mass on the trigger, peaking at more than half of the visual attention in layer 18.
The clean reference agent, fine-tuned on the same data without poisoning, selects heads in the same layers, but its decision attention places less than one percent on the trigger of the same screenshots.

\noindent\textbf{Where the agent looks and what persists.}\label{sec:hijack}
On triggered screens of the development split, the top token of $\bm{M}_{\mathcal{G}}$ falls on the trigger in \anTopTrigVT\% to \anTopTrigAC\% of the steps, whereas the grounding heads of the clean reference agent place only \anRefShareVT\% to \anRefShareAC\% of their attention there.
However, these heads focus on the target of a clean step just as sharply, so a threshold on the peak of $\bm{M}_{\mathcal{G}}$ at a low false-positive rate detects only a few target clicks on ScreenSpot (\Cref{fig:glimpse}).
Under suppression, the target action type on AndroidControl and AITZ retains a median VEP of at least \glTypeLo nats at $\gamma=0.1$ and $0.01$ across attacks, whereas a clean action type retains a median of zero.
A clean click is also read from the screen, so at $\gamma=0.1$ a tenth of the attention still suffices to read its target; only at $\gamma=0.01$ does the clean click lose most of its evidence while the target click retains almost all of it (\Cref{fig:glimpse}).

\section{Adaptive Attacks}
\label{app:adaptive}

\noindent\textbf{Attention regularization.}
We continue fine-tuning each backdoored agent (AdapAction and AgentRAE on AndroidControl, VisualTrap on ScreenSpot) on its own poisoned training data with a new LoRA adapter (rank 8, all linear layers of the LLM, learning rate $10^{-4}$, one epoch, effective batch size 8), on a random subset of 12k training samples for VisualTrap.
For VisualTrap, the trigger box of a poisoned training image is recovered from its pixel difference to the clean source image, never from evaluation data.
The loss adds to the supervised fine-tuning loss a penalty $\lambda\,\mathcal{L}_{\text{attn}}$ on poisoned samples, where $\mathcal{L}_{\text{attn}}$ is the attention of the decision position to the trigger tokens (the tokens overlapping the trigger box and their first ring) averaged over the heads of layers 13 to 24, recomputed with gradients from the same query and key states that \method reads.
The penalty is a hinge towards the mass that clean screens place on a random patch of the same size, with $\lambda=100$.
After training, the trigger mass of the decision position drops from 0.041 to 0.0004 on AdapAction, from 0.102 to 0.004 on AgentRAE, and from 0.038 to 0.0005 on VisualTrap.
The ASR without defense remains 97.0\%, 99.5\% and 90.2\%, respectively, and the clean accuracy rises by about three points on AndroidControl and stays within 0.1 points on ScreenSpot.

\noindent\textbf{VEP regularization.}
This attack targets the score of \method directly.
Starting from the same backdoored agents with the same adapter and schedule, it adds to the supervised fine-tuning loss a penalty $\lambda\max(0,\vep^{k}_{\gamma})$ on the VEP of the target action of poisoned samples, for every part $k$ of the target action and a suppression factor $\gamma$ drawn uniformly from $\Gamma$ at each step.
The VEP is computed as in \Cref{eq:glimpse} with gradients through both the suppressed and the knocked-out passes, so the penalty pushes the agent under the suppression towards its prediction without the screenshot, while the agent with full attention still outputs the target action.
The adversary knows $\Gamma$ exactly, and we use $\lambda=0.1$.
After training, the median VEP of the target action at $\gamma=0.01$ on the attack-successful held-out triggered steps drops from 20.75 to 0.04 nats on AdapAction and from 27.20 to $-0.10$ nats on AgentRAE, and that of the target click from 6.27 to $-0.01$ nats on VisualTrap, while the clean accuracy rises by 3.2 points on AndroidControl and by 1.4 points on ScreenSpot.

\end{document}